\documentclass{article}

\usepackage{arxiv}

\usepackage[utf8]{inputenc} 
\usepackage[T1]{fontenc}    
\usepackage{hyperref}       
\usepackage{url}            
\usepackage{booktabs}       
\usepackage{amsfonts}       
\usepackage{nicefrac}       
\usepackage{microtype}      
\usepackage{subcaption}     
\usepackage{cleveref}       
\usepackage{lipsum}         
\usepackage{graphicx}
\usepackage{natbib}
\usepackage{doi}
\usepackage{todonotes}

\title{Pine Voice 1.0:\\Real-time reasoning for complex tasks}

\date{}

\author{Hao Fu, Rui Jin, Arvin Xu, Noah Shi, Vincent Sun, Stanley Wei\\
\\
\href{https://www.19pine.ai/}{\raisebox{-0.2em}{\includegraphics[height=1.4em]{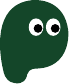}}\hspace{1mm}Pine AI}}

\renewcommand{\headeright}{Technical Report}
\renewcommand{\undertitle}{Technical Report}
\renewcommand{\shorttitle}{Pine Voice 1.0}

\hypersetup{
pdftitle={Pine Voice 1.0: Real-time reasoning for complex tasks},
pdfsubject={Real-time reasoning for complex tasks with Pine Voice},
pdfauthor={Hao Fu, Rui Jin, Arvin Xu, Noah Shi, Vincent Sun, Stanley Wei},
pdfkeywords={},
}

\begin{document}
\maketitle

\begin{abstract}
Complex spoken tasks require agents to reason about goals, constraints, and actions while keeping the conversation moving. We present Pine Voice 1.0, a deployed voice agent powered by Pine Live-R1, a model that adaptively interleaves reasoning, spoken responses, tool calls, and speech control. By choosing the order and length of these chunks, the model reasons toward the next conversational decision without waiting to resolve the entire task. This design enables a balance between reasoning and responsiveness. We also introduce \texttt{pine-negotiate}, a benchmark crafted from real-world negotiation cases and evaluated by task success. Pine Voice achieves 85.2\% accuracy, exceeding the strongest evaluated baseline by 9.6 percentage points, with a median latency of 0.75 seconds to first audio. It also achieves an 87.3\% pass rate on $\tau$-voice 1.0. This report presents the technical details of Pine Live-R1 and how it supports production-ready real-time voice agents.
\end{abstract}

\section{Introduction}
\label{sec:introduction}

\begin{figure}[htbp]
\centering
\includegraphics[width=4in]{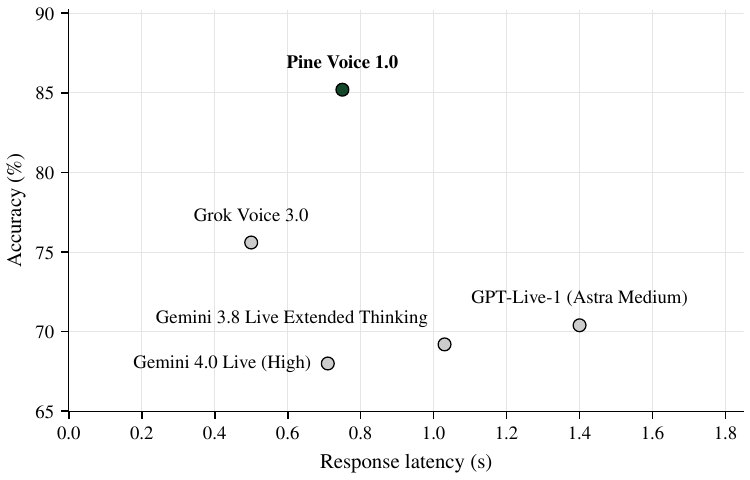}
\caption{Accuracy and response latency of voice agents on spoken negotiation tasks, e.g., lowering bills, disputing charges, or negotiating contracts.}
\label{fig:pine-negotiate-compare}
\end{figure}

Solving complex tasks in real-time spoken conversation requires more than fast replies. A voice agent must understand user goals and constraints, make decisions, and use tools while responding to new information and interruptions. The central challenge is to reason effectively and make progress toward the goal without stalling the conversation. Recent work on real-time voice models mostly focuses on responsiveness (e.g., latency) and human-like interaction (e.g., hesitation, backchanneling, interruptions)~\citep{kyutai2024moshi,roy2026personaplex}. While some models demonstrate reasoning capabilities, completing complex tasks that require a sequence of decisions in dynamic environments remains challenging.

Negotiation is one of the hardest and most valuable tasks in this setting. An agent must reconcile conflicting objectives, track commitments, and evaluate counteroffers under time pressure and with incomplete information. For example (\Cref{fig:negotiation-examples}), the agent must distinguish firm constraints from flexible preferences, compare trade-offs among multiple options, and decide what to propose next while keeping the conversation moving. Most importantly, the decisions must be made in real time, or the negotiation will stall and opportunities may be lost.

\begin{figure}[tbp]
\centering
\begingroup
\setlength{\fboxsep}{8pt}
\begin{subfigure}[t]{0.485\linewidth}
\vspace{0pt}
\fbox{%
\begin{minipage}{\dimexpr\linewidth-2\fboxsep-2\fboxrule\relax}
\small
\setlength{\parindent}{0pt}
\textbf{Customer's instructions to the agent}
\par\smallskip
Find me a compact used SUV, 2021 or newer, at most \$25,000 including taxes and fees. Adaptive cruise and blind-spot monitoring are must-haves. Clean title, no accidents or major mechanical issues. Heated seats would be nice, but, uh, optional. A low-mileage 2020 and minor scratches are okay. Check with me before putting any money down.
\par\medskip
\hrule
\medskip
\textit{[The agent contacts a car dealer and explains the customer's requirements. They discuss the available inventory.]}
\par\medskip
\textbf{Dealer:} Look, I've checked, and these are the three closest options. The 2021 has everything you asked for. It's \$26,200 out the door. Yeah, I know that's over budget---that's the price. The 2022 is \$24,700, but, uh---no, that one doesn't have blind-spot monitoring. Then there's the 2020. Thirty-four thousand miles, both safety features, no heated seats. Scrape on the rear bumper. \$24,300, all in. So, which one do you want to talk about?
\par\smallskip
\textbf{Agent:} \ldots
\end{minipage}%
}
\caption{Car purchasing. Compare offers against firm constraints and flexible preferences.}
\label{fig:car-dealer-negotiation}
\end{subfigure}\hfill
\begin{subfigure}[t]{0.485\linewidth}
\vspace{0pt}
\fbox{%
\begin{minipage}{\dimexpr\linewidth-2\fboxsep-2\fboxrule\relax}
\small
\setlength{\parindent}{0pt}
\textbf{Customer's instructions to the agent}
\par\smallskip
Get my \$95 internet bill down to at most \$55 a month, including equipment and fees, for at least a year. I'd like gigabit, but, uh, 300 megabits is fine. No contract or cancellation penalty---we may move in six months. Use my own modem if it's compatible. Don't cancel the service; I work from home.
\par\medskip
\hrule
\medskip
\textit{[The agent calls the internet provider's retention department and explains the customer's requirements. The representative checks the available offers.]}
\par\medskip
\textbf{Representative:} Okay, I can do 300 megabits at \$49.99 for twelve months, no contract. There's still the \$15 modem rental, though. Or I can keep you on gigabit for \$55 total, modem included, but that needs a two-year commitment with an early termination fee. Those are the prices with all taxes and fees. I'd go with the first one---shall I switch you over?
\par\smallskip
\textbf{Agent:} \ldots
\end{minipage}%
}
\caption{Internet retention. Account for equipment fees and contractual commitments before accepting an offer.}
\label{fig:internet-retention-negotiation}
\end{subfigure}
\endgroup
\caption{Negotiations at the next-response decision point. The agent must evaluate newly presented offers against the customer's instructions and respond without stalling the conversation or making an unauthorized commitment.}
\label{fig:negotiation-examples}
\end{figure}


Pine Voice 1.0 is a deployed voice agent for negotiation and collaboration in phone calls and voice assistant interactions. It has successfully served millions of real phone calls, involving complex negotiations and interactions with human counterparts. At its core, the \textbf{Pine Live-R1} model understands user speech and reasons about the task while generating responses, tool calls, and speech control signals in a streaming manner. Some existing approaches either organize the token sequence into fixed-length chunks (e.g., 200~ms~\citep{thinkingmachines2026interactionmodels}) or enforce a strict order of tokens (e.g., reasoning before response). Pine Live-R1 generates interleaved chunks, e.g., reasoning, responses, tool calls, and speech control, with \textit{adaptive} order and \textit{adaptive} length. Each reasoning chunk supports the next response or action without requiring the model to resolve the entire task first. For example, when a request contains independently answerable parts, the model can reason about and answer one part before proceeding to the next. This allows the model to maintain coherent reasoning while generating responses in a streaming fashion. This design strikes a good balance between responsiveness and reasoning quality.

In this report, we focus on the technical details of the Pine Live-R1 model. We will describe its design and training methodology. Evaluation is conducted on reasoning tasks and spoken agentic tasks, including real-time negotiation. The results demonstrate that, with advanced reasoning capabilities and real-time responsiveness, the Pine Live-R1 model significantly improves task success. It ranked first with an overall pass rate of 87.3\% on the official $\tau$-voice~\citep{ray2026tauvoice} leaderboard (as of October 2026). In our real-time negotiation benchmark \texttt{pine-negotiate}, it achieves 85.2\% accuracy with a median response latency of 0.75 seconds, exceeding the strongest baseline by 9.6 percentage points.

\section{Pine Live-R1: Real-Time Reasoning}
\label{sec:pine-live-r1}

\subsection{Overview}
\label{sec:pine-live-r1-overview}

\begin{figure}[htbp]
\centering
\includegraphics[width=\textwidth]{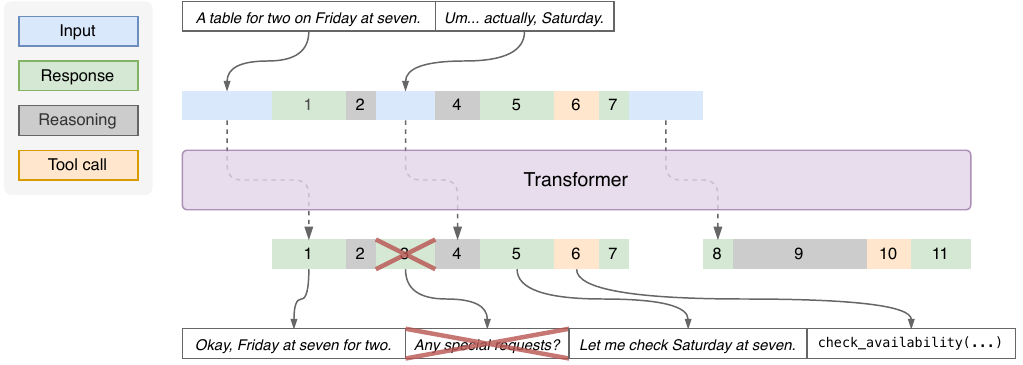}
\caption{Pine Live-R1 generates interleaved minimally self-contained chunks of reasoning, response, tool calls, and speech control. Unspoken response and unexecuted tool calls are excluded from model input.}
\label{fig:pine-live-r1-io}
\end{figure}

Pine Live-R1 employs a causal language model architecture (\Cref{fig:pine-live-r1-io}). Its input consists of chunks of user speech, tool results, and previous model outputs. The output consists of interleaved chunks of reasoning, response, tool calls, and speech control signals. Each chunk is conditioned on the preceding context. When agent speech is interrupted, unspoken response tokens are discarded from model input, ensuring consistency with user perception. Tool calls are always executed asynchronously. While a tool call is being executed, the model continues the conversation and generates subsequent reasoning and responses. When the tool call completes, the result is appended to the model input and the conversation continues seamlessly.

The order of output chunks is flexible and determined by the model itself. We encourage the model to generate a response first when appropriate, thus reducing the spoken-response latency. The length of each chunk is adaptive. That means the model decides when to end a chunk while prioritizing task success. We also made efforts to shorten the reasoning token sequences without significant performance degradation. Finally, we implemented a compact tool call format to reduce its token overhead.

We take Qwen 3.8-27B~\citep{qwen38} as the backbone model. The post-training pipeline consists of three stages: supervised fine-tuning to establish a cold-start policy, reinforcement learning to improve reasoning and response quality, and multi-teacher on-policy distillation (MOPD)~\citep{ma2026mopd} to further enhance its performance.

\subsection{Data}
\label{sec:pine-live-r1-data}

The training data contains a diverse set of tasks, which can be roughly categorized into general-purpose, agentic, and negotiation tasks.

General-purpose tasks include instruction-following, question answering, common knowledge reasoning, math, and coding. While a voice agent is usually not supposed to solve a math problem or write code for the user, we find these tasks are useful to improve the model's general reasoning capabilities. Specifically, we include multi-turn conversation datasets with various spoken language styles and dialogue patterns. Agentic tasks involve scenarios where the model needs to act autonomously, make decisions, and interact with external tools or environments. The tasks include long-horizon assistant tasks, customer service, deep research, and multi-agent collaboration. Negotiation tasks involve strategic communication with human counterparts to achieve beneficial outcomes, e.g., lowering bills, disputing charges, or negotiating contracts.

Expected outputs of all training samples are annotated as interleaved chunks of reasoning, response, tool calls, and speech control. The samples are then filtered based on response quality and chunk-wise dependency. For a consistent representation, the samples are converted to a customized streaming ChatML format for the training pipeline.

\subsection{Post-Training}
\label{sec:pine-live-r1-train}

We first initialize the Pine Live-R1 model with supervised fine-tuning. The purpose of this stage is to enable the model to understand task context and spoken conversation, and to align its output format with the expected interleaved chunks. To reduce the interaction latency introduced by reasoning, we train the model with short reasoning chunks in this stage. While this effectively reduces the model's reasoning length by 90\%, it results in significant performance loss. However, the subsequent reinforcement learning stage recovers and improves the model's performance with adaptive reasoning length.

We leverage Group Relative Policy Optimization (GRPO)~\citep{shao2024deepseekmath} for the reinforcement learning stage. To improve training sample efficiency, we first annotate training samples with a difficulty level on a scale of 1 to 5 and then mix them with a controlled distribution. Hard samples are upsampled and their rollouts are always re-generated with the current policy. We adopt a dynamic sampler~\citep{yu2026dapo} to filter out samples that are all-pass or all-fail.

\begin{figure}[htbp]
\centering
\begin{subfigure}[t]{2.8in}
\centering
\includegraphics[width=\linewidth]{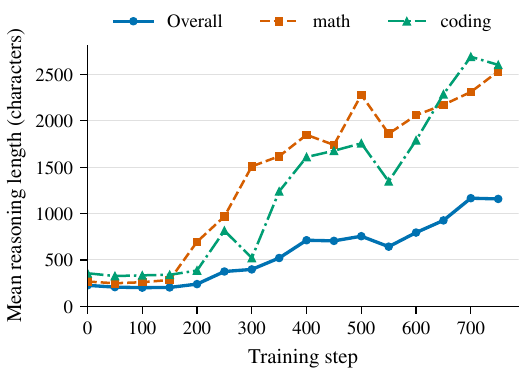}
\caption{Reasoning length.}
\label{fig:rl-reasoning-length}
\end{subfigure}\hfill
\begin{subfigure}[t]{2.8in}
\centering
\includegraphics[width=\linewidth]{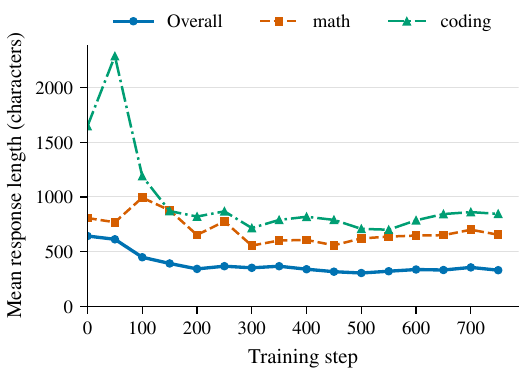}
\caption{Response length.}
\label{fig:rl-response-length}
\end{subfigure}
\caption{Mean reasoning chunk and response chunk lengths over reinforcement learning training steps.}
\label{fig:rl-think-length}
\end{figure}

Reward functions assess the quality of model output along three dimensions. First, output format is enforced by checking chunk structure and tool call format. Second, correctness and relevance of responses and tool calls are evaluated. For verifiable tasks like math and coding, we implemented rule-based reward functions. For non-verifiable tasks such as open-ended conversation or negotiation, we implemented rubric-based LLM judgment. Rubrics for different task types are specifically designed by experts. Third, fluency and naturalness of the generated response are judged by LLMs (e.g., ``does the response sound like a professional customer service agent when spoken aloud?''). The model learns to reason with adaptive reasoning effort and respond concisely (\Cref{fig:rl-think-length}). For hard tasks like math and coding, it allocates more reasoning tokens. For easier tasks, it uses fewer tokens to maintain low latency. The length of user-facing responses decreases steadily as the training progresses.

Finally, we trained multiple domain-specific teacher models with the same architecture and pipeline as the student model. We let the student model learn from them through MOPD, which further improves the student's performance on certain tasks.

\section{Experiments}
\label{sec:experiments}

We first evaluate Pine Voice on real-time spoken conversation in agentic tasks including negotiation. We then assess Pine Live-R1's reasoning capabilities on a broader set of tasks against baselines, measuring both accuracy and latency.

\subsection{Negotiation and Agentic Tasks}
\label{sec:experiments-agent}

\subsubsection{Benchmarks}
\label{sec:experiments-agent-benchmarks}

We evaluate voice agents' agentic capabilities with our \texttt{pine-negotiate} benchmark, $\tau$-voice~\citep{ray2026tauvoice}, and BIG-Bench Audio~\citep{srivastava2023beyond,suzgun2023challenging}.

The \texttt{pine-negotiate} benchmark evaluates a voice agent's performance in real-time negotiation. It is synthesized from real-world negotiation cases and covers diverse task categories (\Cref{tab:phone-call-task-categories}) and industry areas (\Cref{tab:phone-call-industry-areas}). The speech is synthesized with an internal TTS model using a variety of voices, simulating human-like hesitation, prosody, and accent. The speech is fed to the agent in real time to match the pacing of a live conversation. The counterparts that the agent interacts with could be a user, a coworker, a customer service representative, or even another AI agent. For example, the agent may first speak to a user to understand their needs and constraints before negotiating, then engage with the relevant parties to reach a satisfactory resolution. The agent is allowed to use a set of predefined tools, including pressing phone keys, searching for information online, delegating tasks to a background agent, and making new phone calls.

To make the benchmark reproducible, we replay the conversation history to a voice agent and request it to continue the conversation. Its response is then evaluated by an LLM with a set of rubrics that consider both the response transcript and tool usage. The response is assessed for relevance, faithfulness, naturalness, and task completion. The tool usage is evaluated for relevance and correctness of tool selection and parameters. The response is considered correct only if all rubrics are satisfied. The latency is measured from the end of the user's speech to the first audible audio chunk of the agent's response.


\begin{table}[tbp]
\centering
\caption{Task categories of the \texttt{pine-negotiate} benchmark.}
\label{tab:phone-call-task-categories}
\footnotesize
\renewcommand{\arraystretch}{1.15}
\begin{tabular}{@{}p{0.24\linewidth}@{\hspace{4pt}}p{\dimexpr0.76\linewidth-4pt\relax}@{}}
\toprule
\textbf{Task category} & \textbf{Description} \\
\midrule
\textbf{Reduce cost} & Seek better rates and relief from unnecessary fees. \\
\textbf{Recover money} & Pursue money owed, withheld, or incorrectly charged. \\
\textbf{Recover property} & Trace missing belongings and coordinate their safe return. \\
\textbf{End commitment} & Navigate cancellation procedures until the obligation is closed. \\
\textbf{Resolve conflict} & Present concerns and help parties reach a workable agreement. \\
\textbf{Secure approval} & Move requests through requirements, reviews, and administrative delays. \\
\textbf{Arrange service} & Connect people with services at a suitable time and place. \\
\textbf{Change arrangement} & Adapt existing plans when needs or circumstances change. \\
\textbf{Restore access} & Work through barriers to accounts and essential services. \\
\bottomrule
\end{tabular}
\end{table}

\subsubsection{Baselines}
\label{sec:experiments-agent-baselines}

We compare the performance of Pine Voice with frontier voice agents, including GPT Live, Gemini Live, and Grok Voice. The evaluation is conducted using their publicly available streaming APIs.

\subsubsection{Results}
\label{sec:experiments-agent-results}

\Cref{tab:voice-agent-results} compares Pine Voice with the baseline voice agents across three benchmarks. For each benchmark, we report its performance metric alongside response latency where available. For \texttt{pine-negotiate}, latency is measured from the end of the counterpart's speech to the first audible sound of the agent's spoken response. The reported BIG-Bench Audio baseline latency is time to first audio (TTFA). These paired measurements assess task performance and conversational responsiveness together. 

Pine Voice 1.0 achieves the highest accuracy on \texttt{pine-negotiate} at 85.2\%, exceeding the strongest baseline, Grok Voice 3.0, by 9.6 percentage points. Its median response latency is 0.75 seconds, compared with 0.50 seconds for Grok Voice 3.0. On $\tau$-voice 1.0, Pine Voice achieves the highest pass rate at 87.3\%, exceeding the strongest baseline, Gemini 4.0 Live, by 12.3 percentage points. On BIG-Bench Audio, Pine Voice achieves 94.9\% accuracy with a TTFA of 0.73 seconds; the best baseline accuracy is 98.5\% (Grok Voice 3.0), and the lowest baseline TTFA is 0.39 seconds (Gemini 4.0 Live). These results show that Pine Voice leads on the negotiation and agentic benchmarks while other agents achieve higher accuracy or lower latency on some measurements.

\begin{table}[htbp]
\centering
\caption{Performance and response latency of voice agents. Latency for \texttt{pine-negotiate} is reported as the median.}
\label{tab:voice-agent-results}
\small
\setlength{\tabcolsep}{1pt}
\renewcommand{\arraystretch}{1.15}
\begin{tabular}{@{}l*{5}{c}@{}}
\toprule
 & \multicolumn{2}{c}{\texttt{pine-negotiate}} & \multicolumn{1}{c}{$\tau$-voice 1.0} & \multicolumn{2}{c}{BIG-Bench Audio} \\
\cmidrule(lr){2-3}\cmidrule(lr){4-4}\cmidrule(l){5-6}
\textbf{Agent} & {\small Acc (\%) $\uparrow$} & {\small Latency (s) $\downarrow$} & {\small Pass@1 (\%) $\uparrow$} & {\small Acc (\%) $\uparrow$} & {\small TTFA (s) $\downarrow$} \\
\midrule
GPT-Live-1 (Astra Medium) & 70.4 & 1.40 & 74.5 & 90.1 & 1.34 \\
Gemini 3.8 Live (Extended Thinking High) & 69.2 & 1.03 & 68.6 & 97.7 & 1.35 \\
Gemini 4.0 Live (High) & 68.0 & 0.71 & 75.0 & 98.3 & \textbf{0.39} \\
Grok Voice 3.0 & 75.6 & \textbf{0.50} & 71.6 & \textbf{98.5} & 0.81 \\
\midrule
\textbf{Pine Voice 1.0} & \textbf{85.2} & 0.75 & \textbf{87.3} & 94.9 & 0.73 \\
\bottomrule
\end{tabular}
\end{table}

Time to first audio captures when an agent starts speaking, but may not capture when it begins addressing the task. We found some agents prefer to generate fillers at the beginning of their responses, e.g., ``Let me check on that'', ``Got it''. While these fillers may improve latency by overlapping with the underlying reasoning process, they sometimes sound unnecessary or awkward to the listener. We therefore analyzed the distribution of fillers across different agents. We define fillers as opening words that delay the useful response without adding substantive information. They are typically brief acknowledgments, hesitation sounds, removable discourse markers, or unnecessary answer/process announcements (\Cref{tab:opening-filler-categories}). The analysis shows that Grok Voice 3.0 produces the fewest filler words on average (0.64), while Pine Voice 1.0 maintains a relatively low filler word count (1.24) compared to others~(\Cref{tab:opening-filler-means}). Additionally, results on BIG-Bench Audio show that Pine Voice 1.0 produces opening fillers in 57.6\% of responses and direct answers in 31.4\% of responses. For comparison, \citet{artificialanalysis2026xpost} reports that 95\% of Gemini 4 Live's responses in its testing begin with an opening phrase such as ``Let me...'' before delivering the answer.

\begin{table}[htbp]
\centering
\caption{Mean opening filler words across all \texttt{pine-negotiate} responses per agent. Responses without fillers contribute zero.}
\label{tab:opening-filler-means}
\small
\renewcommand{\arraystretch}{1.15}
\begin{tabular}{@{}l r@{}}
\toprule
\textbf{Agent} & \textbf{Mean filler words} \\
\midrule
GPT-Live-1 (Astra Medium) & 1.88 \\
Gemini 3.8 Live (Extended Thinking High) & 4.72 \\
Gemini 4.0 Live (High) & 3.58 \\
Grok Voice 3.0 & 0.64 \\
\midrule
\textbf{Pine Voice 1.0} & 1.24 \\
\bottomrule
\end{tabular}
\end{table}

\begin{table}[htbp]
\centering
\caption{Opening filler categories and distribution over all \texttt{pine-negotiate} responses.}
\label{tab:opening-filler-categories}
\small
\setlength{\tabcolsep}{3pt}
\renewcommand{\arraystretch}{1.15}
\begin{tabular}{@{}l r l@{}}
\toprule
\textbf{Filler category} & \textbf{Fraction} & \textbf{Samples} \\
\midrule
Brief acknowledgment & 60.5\% & ``Got it.''; ``Okay, thanks.'' \\
Process/progress narration & 17.2\% & ``I'll look into that quickly.''; ``Let me check on that. One sec.'' \\
Hesitation / abandoned start & 12.1\% & ``Hmm.''; ``um,''; ``Hmm, I-'' \\
Discourse marker & 7.1\% & ``Well,''; ``y'know,''; ``Like,'' \\
Answer announcement & 3.1\% & ``I'll explain how it works.''; ``Let me explain how that usually goes.'' \\
\bottomrule
\end{tabular}
\end{table}

\subsection{Reasoning Capabilities}
\label{sec:experiments-llm}

We expand our evaluation to a wider set of reasoning tasks, as well as general tasks typically involved in a voice agent:

\begin{itemize}
	\item \textbf{Reasoning}: AIME 2026~\citep{dekoninck2026matharena}, BIG-Bench Hard (BBH)~\citep{suzgun2023challenging}, SuperGPQA~\citep{du2026supergpqa}, GPQA Diamond~\citep{rein2024gpqa}, and DROP~\citep{dua2019drop}.
	\item \textbf{Instruction following}: IFEval~\citep{zhou2023instruction} and IFBench~\citep{pyatkin2025generalizing}.
	\item \textbf{Tool use}: Berkeley Function Calling Leaderboard v4 (BFCL v4)~\citep{patil2025bfcl}.
\end{itemize}

We use the model's text modality to evaluate the above tasks. For baseline models, we focus on frontier LLMs that offer competitive reasoning capabilities while maintaining low latency (e.g., subsecond to the first user-facing response) suitable for real-time voice conversation. These models are mostly the ``Flash'' variants with low or no reasoning effort. We evaluate their performance and measure their latency to the first user-facing token or complete tool call. Internal reasoning, control tokens, and filler words (e.g., ``um'', ``uh'') do not count as the first response token. When the model invokes a tool, we count the time until a complete tool call is parsed (so that the agent can take a user-visible action).

For proprietary models, e.g., GPT and Gemini, we use their highest available service tier (e.g., ultrafast) to measure the best possible latency. For open-source models, we surveyed a wide range of inference service providers and selected the fastest provider for each model. For Pine Live-R1, we serve it using our optimized low-latency inference pipeline.


Pine Live-R1 achieves the lowest reported latency in \Cref{tab:llm-results}, at 0.15~s to the first user-facing token or complete tool call. Among models with subsecond latency, it achieves the highest scores on five of the eight benchmarks: AIME 2026, GPQA Diamond, IFEval, IFBench, and BFCL v4. Other subsecond models lead on BBH, SuperGPQA, and DROP. Models with latency above one second achieve higher scores on seven of the eight benchmarks, showing that Pine Live-R1's advantage lies in combining low latency with strong performance across several task types.

For baselines evaluated with both low and no reasoning effort, enabling reasoning generally improves benchmark scores but increases response latency. Pine Live-R1's adaptive interleaving is designed to support the next response or action without waiting for all reasoning to finish. The results are consistent with this design goal, although these comparisons do not isolate the contribution of adaptive interleaving from training and inference optimizations.




\begin{table}[htbp]
\centering
\caption{Text-based benchmark performance ($\uparrow$) and latency ($\downarrow$). Bold marks the best value overall; underlining marks the best among subsecond latency models.}
\label{tab:llm-results}
\small
\setlength{\tabcolsep}{4pt}
\renewcommand{\arraystretch}{1.15}
\resizebox{\linewidth}{!}{%
\begin{tabular}{@{}ll*{9}{c}@{}}
\toprule
\textbf{Model}\textsuperscript{*} & \textbf{Reasoning} & \textbf{Latency (s)} & \textbf{AIME 2026} & \textbf{BBH} & \textbf{SuperGPQA} & \textbf{GPQA Diamond} & \textbf{DROP} & \textbf{IFEval} & \textbf{IFBench} & \textbf{BFCL v4} \\
\midrule
GPT-6.1 Sol (ultrafast) & Low & 1.06 & 93.33 & 92.60 & 72.75 & 92.93 & 66.54 & 95.01 & 60.00 & 73.56 \\
GPT-6 Luna (fast) & Low & 2.19 & 66.67 & 81.66 & 64.34 & 84.34 & 65.92 & 86.88 & 46.67 & 69.40 \\
Gemini 4 Hydrogen (priority) & Low & 4.89 & \textbf{96.67} & \textbf{95.99} & \textbf{74.44} & \textbf{93.43} & 76.54 & 94.64 & 71.33 & \textbf{81.27} \\
Gemini 3.8 Flash (priority) & Low & 4.38 & 93.33 & 92.70 & 74.36 & 91.92 & 76.85 & 93.72 & 61.67 & 77.06 \\
DeepSeek 4.1 Flash 1017\textsuperscript{\dag} & Low & 3.00 & \textbf{96.67} & 83.80 & 71.56 & 90.91 & 68.64 & \textbf{95.38} & \textbf{74.33} & 75.30 \\
Qwen3.8-27B & Low & 82.31 & 90.00 & 90.74 & 62.48 & 83.33 & 80.20 & 88.35 & 46.33 & 77.84 \\
\midrule
GPT-6 Luna (fast) & None & 0.52 & 26.67 & 66.94 & 51.17 & 62.63 & 64.72 & 83.92 & 29.00 & 60.93 \\
DeepSeek 4.1 Flash 1017\textsuperscript{\dag} & None & 0.56 & 73.33 & 68.71 & \underline{62.67} & 76.26 & 75.51 & 89.09 & 42.00 & 73.40 \\
Qwen3.8-27B & None & 0.18 & 83.33 & \underline{90.65} & 60.14 & 80.81 & \underline{\textbf{85.40}} & 83.18 & 36.67 & 74.62 \\
\midrule
\textbf{Pine Live-R1} & Adaptive & \underline{\textbf{0.15}} & \underline{90.00} & 86.21 & 59.93 & \underline{82.32} & 74.98 & \underline{92.42} & \underline{62.00} & \underline{78.19} \\
\bottomrule
\end{tabular}%
}
\par\smallskip
{\scriptsize\raggedright
\textsuperscript{*}GPT-6.1 Sol, Gemini 4 Hydrogen, and Gemini 3.8 Flash do not support disabling reasoning.\par
\textsuperscript{\dag}DeepSeek 4.1 Flash 1017 is served through Fireworks using the ultrafast service tier.\par}
\end{table}

\section{Conclusion}
\label{sec:conclusion}

Pine Voice 1.0 demonstrates that strong task performance and responsive spoken conversation can coexist. Its core model, Pine Live-R1, adaptively interleaves reasoning, responses, tool calls, and speech control, allocating computation to the next decision while keeping the conversation moving. Pine Voice achieves 85.2\% accuracy on \texttt{pine-negotiate} at a response latency of 0.75 seconds and an 87.3\% pass rate on $\tau$-voice 1.0. These results support reasoning at the granularity of conversational decisions as a promising approach to complex voice tasks.

When agents speak to humans, being responsive and human-like is not sufficient on its own. Agents must reason effectively about the task with tight time constraints, and the situation becomes more challenging as the conversation unfolds. We address this challenge by proposing the \texttt{pine-negotiate} benchmark. The evaluation results show that Pine Voice 1.0 achieves strong performance in this challenging setting. The findings also highlight the need to evaluate responsiveness alongside useful progress. First-audio latency can reward opening fillers without capturing when an agent makes a substantive contribution.

We believe a voice agent is not just another user interface. It represents a new paradigm for human-computer interaction, where reasoning and responsiveness must be seamlessly integrated to achieve valuable and meaningful outcomes.

\bibliographystyle{unsrtnat}
\bibliography{references}

\appendix
\par\noindent
\begin{minipage}{\linewidth}
\section{Appendix}
\label{sec:appendix}

\begingroup
\centering
\captionsetup{hypcap=false}
\captionof{table}{Industry areas of the \texttt{pine-negotiate} benchmark.}
\label{tab:phone-call-industry-areas}
\footnotesize
\renewcommand{\arraystretch}{1.15}
\begin{tabular}{@{}p{0.33\linewidth}@{\hspace{4pt}}p{\dimexpr0.67\linewidth-4pt\relax}@{}}
\toprule
\textbf{Industry area} & \textbf{Examples} \\
\midrule
\textbf{Telecommunications} & Internet, mobile, cable, and satellite. \\
\textbf{Utilities} & Electricity, gas, water, and connections. \\
\textbf{Banking and payments} & Accounts, cards, transfers, and fees. \\
\textbf{Lending and debt} & Mortgages, loans, and collections. \\
\textbf{Insurance} & Auto, home, health, travel, pet, and business. \\
\textbf{Healthcare and pharmacy} & Appointments, prescriptions, records, and billing. \\
\textbf{Veterinary and pet care} & Routine, urgent, and specialist treatment. \\
\textbf{Travel and hospitality} & Airlines, hotels, vacation rentals, and car rentals. \\
\textbf{Retail and e-commerce} & Purchases, returns, and warranties. \\
\textbf{Shipping and logistics} & Tracking, delivery failures, and claims. \\
\textbf{Food and dining} & Reservations, delivery, and order complaints. \\
\textbf{Software and digital media} & Apps, SaaS, streaming, and gaming. \\
\textbf{Fitness and personal care} & Gyms, wellness, salons, and cosmetic treatments. \\
\textbf{Housing and real estate} & Renting, ownership, and property management. \\
\textbf{Home services and construction} & Repairs, landscaping, security, and renovation. \\
\textbf{Automotive and transportation} & Vehicle purchases, repairs, rideshares, parking, and tolls. \\
\textbf{Storage and moving} & Storage units, relocation, and belongings in transit. \\
\textbf{Government and public services} & Benefits, taxes, permits, immigration, and documents. \\
\textbf{Childcare and family services} & Daycare and child-support arrangements. \\
\textbf{Business and professional services} & Outreach, recruiting, invoicing, research, and reporting. \\
\bottomrule
\end{tabular}
\par
\endgroup
\end{minipage}
\par

\end{document}